%% file: main.tex
\documentclass{article}

\usepackage[preprint]{neurips_2025}

\usepackage[utf8]{inputenc}
\usepackage[T1]{fontenc}
\usepackage{url}
\usepackage{hyperref}
\usepackage{booktabs}
\usepackage{amsmath,amssymb,amsthm}
\usepackage{multirow}
\usepackage{graphicx}
\usepackage{xcolor}
\usepackage{enumitem}
\usepackage{algorithm}
\usepackage{algpseudocode}
\usepackage{caption}
\usepackage{subcaption}
\usepackage{array}
\usepackage{tabularx}
\usepackage{colortbl}
\usepackage{setspace}

\usepackage{listings}
\usepackage{xcolor}

\usepackage[normalem]{ulem}
\usepackage{float}

\definecolor{agentblue}{RGB}{79, 70, 229}
\definecolor{lightgray}{RGB}{245, 245, 245}
\definecolor{goodgreen}{RGB}{22, 163, 74}
\definecolor{badred}{RGB}{220, 38, 38}
\definecolor{highlightrow}{RGB}{236, 252, 243}

\hypersetup{
  colorlinks=true,
  linkcolor=agentblue,
  citecolor=agentblue,
  urlcolor=agentblue,
}

\theoremstyle{definition}

\title{\textbf{AgentOpt v0.2 Technical Report}\\Cost-Efficient Multi-Objective Client-Side Optimization \\ for LLM Agent Systems}
\author{
  Yueli He\textsuperscript{1}\quad
  Haotai Weng\textsuperscript{2}\quad
  Aavyan Kapoor\textsuperscript{3}\quad
  Eugene Wu\textsuperscript{4}\quad
  Nairen Cao\textsuperscript{5,1}\quad
  Qian Xie\textsuperscript{4,6}\thanks{Corresponding author: Qian Xie (\href{mailto:qx66@cornell.edu}{\texttt{qx66@cornell.edu}}).}\\[0.6em]
  \normalfont\small
  \textsuperscript{1}New York University\quad
  \textsuperscript{2}South China University of Technology\\
  \normalfont\small
  \textsuperscript{3}Thomas Edison EnergySmart Charter School\quad
  \textsuperscript{4}Columbia University\\
  \normalfont\small
  \textsuperscript{5}Shanghai University of Finance and Economics\quad
  \textsuperscript{6}Cornell University
}
\date{}
\begin{document}
\maketitle
\begin{abstract}
Choosing a model for each role in an LLM workflow requires comparing complete assignments on task quality and deployment cost. Evaluating every assignment becomes expensive as the number of roles and candidate models grows.

AgentOpt is a framework-agnostic software package for evaluating and selecting LLM agent configurations. It tracks model usage, cost, and latency while evaluating candidate model assignments. Building on the single-objective search in v0.1, v0.2 adds Pareto recommendations over task quality and deployment cost. The core algorithm for these recommendations, Cost-Coupled Gittins (CC-Gittins), uses the coupling between evaluation and deployment costs to decide which assignments to evaluate next. An interactive interface lets developers follow the search and inspect the recommended configurations before choosing one that fits their deployment budget.

Our companion study evaluated CC-Gittins through offline replay on eight benchmarks spanning two to five roles and up to 1,681 candidate assignments. At the checkpoint corresponding to 30\% of exhaustive evaluation cost, mean precision against the empirical reference Pareto frontier ranged from 82\% to 100\%, and mean recall ranged from 65\% to 100\% across benchmarks. Results for each fixed benchmark matrix were averaged over 20 search seeds.
\end{abstract}

\noindent
\href{https://agentoptimizer.github.io/agentopt/}{\textbf{Project Page}}
\enspace\textbar\enspace
\href{https://github.com/AgentOptimizer/agentopt}{\textbf{Code}}
\enspace\textbar\enspace
\href{https://agentoptimizer.github.io/agentopt/blog/2026/11/30/why-your-agent-needs-a-model-combo-optimizer-not-just-a-model/}{\textbf{Blog}}
\enspace\textbar\enspace
\href{https://agentoptimizer.github.io/agentopt/demo/}{\textbf{Demo}}
\enspace\textbar\enspace
\href{https://github.com/AgentOptimizer/agentopt-research/tree/9be395d59558c9612e7707010b6600134ca345c4/data}{\textbf{Benchmark Data}}\par

\input{sections/introduction}
\input{sections/workflow}
\input{sections/evaluation_allocation}
\input{sections/hotpotqa}
\input{sections/evaluation}
\section{Conclusion}
AgentOpt v0.2 lets developers compare quality and deployment cost for complete model assignments from one search and inspect the recommendations through an interactive interface. In the HotpotQA and MathQA analyses, the quality and cost effects of changing a model depended on its role and partner. In v0.2.1, we plan to extend selection to (model, harness) combinations.
\section*{Acknowledgements}
This project received funding from DAPLab corporate support in the form of funding and/or compute from Amazon, IntellectAI, Infosys, Tidalwave, Veris, Shopify, Microsoft, Thinking Machines, Dandy, Perplexity, and Daytona.

We thank all authors of AgentOpt v0.1 for their contributions to the project, with special thanks to Wenyue Hua and Tianyi Peng for leading the v0.1 effort.
\setlength{\bibsep}{2pt plus 0.5pt}
\bibliographystyle{plainnat}
\bibliography{release-sources}
\appendix
\setcounter{table}{0}
\renewcommand{\thetable}{\thesection\arabic{table}}
\renewcommand{\theHtable}{appendix.\thesection.\arabic{table}}
\input{sections/pareto_frontiers}
\end{document}

%% file: sections/introduction.tex
\section{Introduction}
Server-side scheduling, batching, and caching improve how model requests are served. Agent developers can complement these improvements by choosing which models fill the roles in their workflow under application-specific quality, cost, and latency requirements \citep{hua2026agentopt}. AgentOpt supports these client-side decisions by evaluating candidate configurations before deployment. A request-level routing policy typically makes its selection as requests arrive.

In an agentic workflow, one model can plan how to answer a question and another can execute the plan. In an answerer--critic workflow, the first model drafts an answer and the second reviews it. Here, a configuration specifies one model for each role while keeping the workflow fixed. Its quality depends on how those models work together. In a planner--solver workflow, for example, changing the planner changes the solver's input and can affect its behavior and token use. Scoring the final answer evaluates the models together, including interactions that standalone scores miss.

With ten candidate models for each of three roles, there are 1,000 assignments. Testing each on 200 questions would take 200,000 workflow evaluations, each of which may involve several model calls. AgentOpt v0.1 introduced model-call tracking and cost-efficient single-objective search for a model assignment \citep{hua2026agentopt}. Developers can use task quality as the objective or combine it with deployment cost and latency in a weighted score. In practice, developers may want to see how much quality a higher deployment cost buys before deciding on a budget or fixing those weights.

AgentOpt v0.2 adds Pareto recommendations over task quality and deployment cost. An assignment lies on this frontier if no other assignment scores at least as well and costs no more, with a strict improvement in at least one measure. Cost-Coupled Gittins (CC-Gittins) allocates evaluations across assignments and estimates this frontier as the search runs \citep{xie2026roles}. An interactive interface shows evaluation spending, the estimated frontier, and the model assignments behind its recommendations. Developers can use one search to choose assignments for different deployment budgets. The evaluation budget pays for finding candidates, and the selected assignment's cost recurs with each deployed query.

%% file: sections/workflow.tex
\section{Using AgentOpt with an existing workflow}
Developers provide an agent, a list of candidate models for each role, an evaluation dataset, and a function that scores the agent's final output. The evaluation runtime instantiates the existing workflow with each candidate role mapping and scores its output. The tracker attributes HTTP calls to their assignment and question, allowing supported clients to use the same evaluation interface across frameworks. It records input and output tokens and API latency and estimates cost using model-specific rates. The selector uses the observed scores and costs from this runtime to decide which assignments to test next \citep{software}. Gittins requires recorded token usage and known model prices. Developers can supply \texttt{model\_prices} for models whose rates are unavailable in the package.

By default, \texttt{ModelSelector} uses Gittins in single-objective mode and returns one recommended assignment when enough evaluations are available. The task score is the default objective. Developers can also penalize normalized deployment cost or workflow runtime in that objective. In multi-objective mode, AgentOpt returns a set of recommendations that trade off quality against deployment cost.

The example below uses an existing planner--solver agent. \texttt{Agent} is the workflow class, \texttt{planner\_models} and \texttt{solver\_models} are the candidate lists, and \texttt{examples} contains input--reference pairs. The scoring function compares a reference with the agent's output and returns a score between 0 and 1, the default range for Gittins. The search has a soft budget of \$1 for evaluating candidate assignments. After the search, \texttt{choose} takes the assignment with the highest conservative quality estimate among recommendations whose conservative estimate of mean deployment cost fits the deployment limit. Here that limit is \$0.001 per query, equivalent to \$1 per 1,000 queries. Actual per-query costs can vary with token usage and model prices.

\begin{minipage}{\linewidth}
\begin{lstlisting}[language=Python]
from agentopt import ModelSelector

models = {"planner": planner_models, "solver": solver_models}
selector = ModelSelector(
    agent=Agent, models=models, dataset=examples, eval_fn=score,
    objective_mode="multi", max_search_cost_usd=1.0, upload=False,
)
result = selector.select_best()
choice = result.choose(max_cost_usd=0.001)
if choice is not None:
    print(choice.combo)
\end{lstlisting}
\end{minipage}\par
\noindent
\texttt{choose} returns \texttt{None} when no recommendation meets the deployment limit. A search that ends during warm-up can also return observations without a recommendation. In this example, \texttt{upload=False} keeps AgentOpt's evaluation results local. The workflow continues to use its configured model providers. In multi-objective mode, \texttt{result.get\_recommendations()} returns the estimated Pareto set. Pass the selected \texttt{choice.combo} mapping to the workflow when you are ready to evaluate it for deployment. The result also holds observed scores, estimated costs, and latencies for evaluated assignments and can export these records with \texttt{result.to\_csv(path)}.

AgentOpt can track model calls from external agent processes that use its proxy settings, as illustrated by the repository's \href{https://github.com/AgentOptimizer/agentopt/blob/c0d87dec9b68bccc35b8dadfc23fe2b57344444c/examples/selection/local/openharness.py}{OpenHarness example}.

%% file: sections/evaluation_allocation.tex
\section{Allocating evaluations and stopping a search}
AgentOpt starts by evaluating each assignment on a small batch of questions. It then uses those results to decide which assignment to evaluate next. Each evaluation runs one assignment on one benchmark question.

\paragraph{How costs are used.} Evaluation spend is the running estimate of new model-call costs during the search, calculated from tracked token usage and model prices. The selector uses estimated evaluation costs to decide which assignments are worth testing further. With a dollar cap, it also checks the expected additional charge against the remaining budget.

Deployment cost is the estimated mean cost per query of running a particular assignment over the benchmark. Assignments that are expensive to deploy generally cost more to evaluate, because both involve running the same workflow. CC-Gittins uses this relationship when allocating evaluations. For partially evaluated assignments, it adjusts estimated quality downward and estimated cost upward to account for uncertainty. The Pareto recommendations use these adjusted estimates, or the observed means for assignments evaluated on every benchmark question. The companion paper gives the full estimation procedure \citep{xie2026roles}.

\paragraph{Single- and multi-objective search.} In single-objective mode, Gittins uses an index to decide which unfinished assignment to evaluate next. The index accounts for observed scores and uncertainty about the assignment's final benchmark objective. It also uses the estimated dollar cost per question from that assignment's warm-up runs, scaled by \verb|cost_scaling_factor| ($10^{-4}$ by default). The optional \verb|lambda_cost| parameter sets the penalty for normalized deployment cost in the objective used to rank assignments.

In multi-objective mode, one CC-Gittins controller seeks higher quality and the other seeks lower deployment cost. They take turns choosing which assignment to evaluate using a Gittins index that accounts for expected evaluation cost. Both update their estimates from each batch \citep{xie2026roles}.

\begin{figure}[H]
\centering
\includegraphics[width=\linewidth]{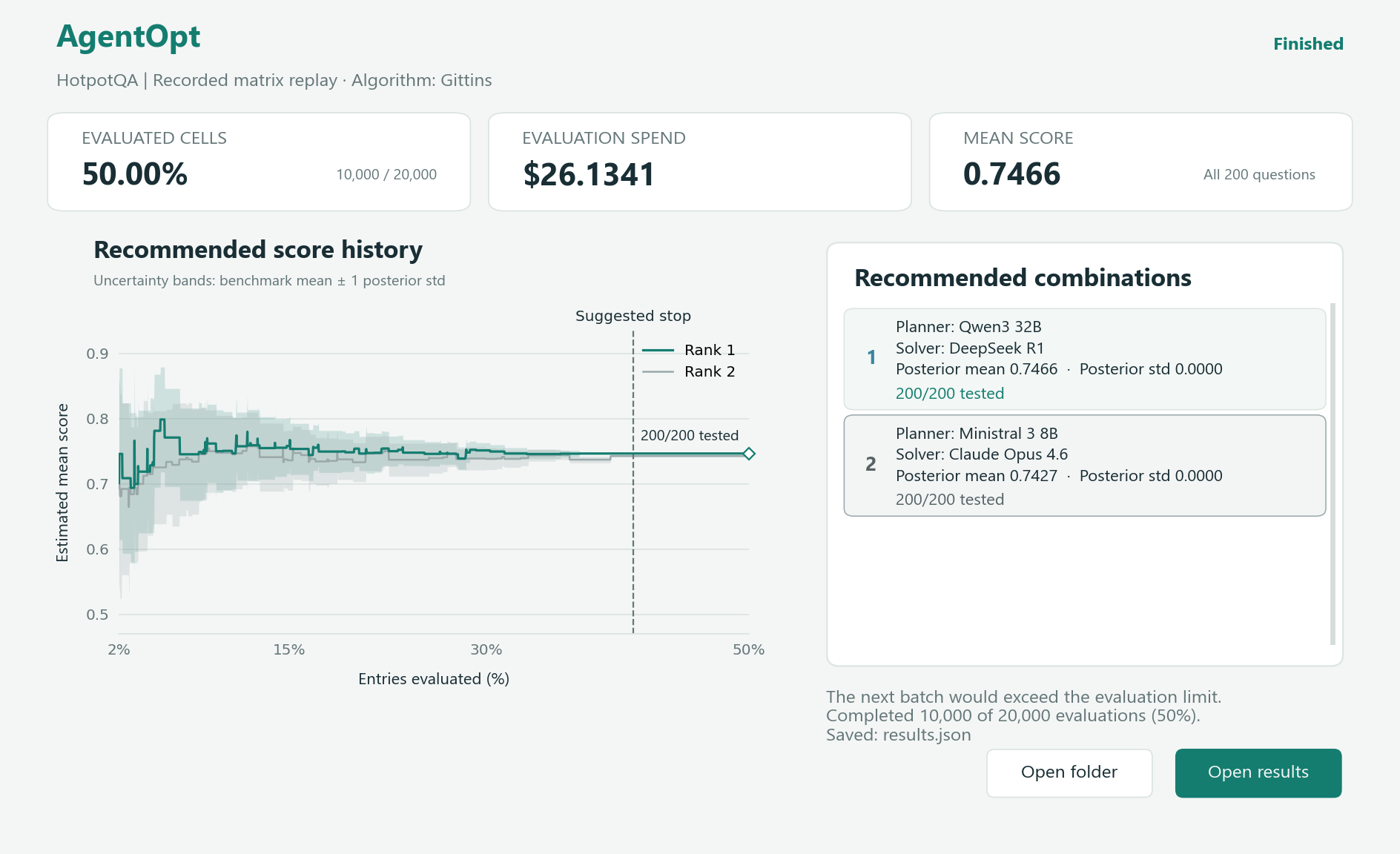}
\caption{Single-objective Gittins on HotpotQA. The two curves show the estimated mean token-level F1 over all 200 questions for the assignments ranked first and second after each reported search update. The assignment behind each curve can change as the rankings change. Shading shows one posterior standard deviation on either side of the estimated mean. The marker at the end of the leading curve is a filled circle while that assignment has untested questions and an open diamond once all 200 have been evaluated. \emph{Suggested stop} marks the first advice to stop. Recorded evaluation cost at the count limit was \$26.1341.}
\label{fig:single}
\end{figure}

\paragraph{Reading the HotpotQA replays.} Figures~\ref{fig:single} and~\ref{fig:local} show single- and multi-objective searches on the same recorded HotpotQA matrix. Quality is token-level F1, based on the overlap between predicted and reference answers. The dashboards show F1 on its 0--1 scale. The results in the text and tables use F1 points on a 0--100 scale. Both runs used seed 42, batches of four, and a limit of 10,000 out of 20,000 possible assignment--question evaluations. Each search accessed only the recorded outcomes for the cells it requested. The spend shown sums those cells' recorded estimated API costs.

\paragraph{Search limits and user controls.} Both modes support an evaluation-count budget (\verb|observation_budget_fraction|) and a soft dollar limit on evaluation spend (\verb|max_search_cost_usd|). Both limits include warm-up. With 100 assignments and 200 questions, a fraction of 0.10 allows up to 2,000 evaluations. If warm-up evaluates four questions per assignment, it uses 400 of those evaluations. The count limit must cover warm-up, and each adaptive batch must fit the remaining count. Recorded costs for scheduled work can take total spend above the dollar limit. Under a dollar limit, an unknown charge blocks further scheduling. If the limit ends warm-up early, the run can return partial observations before any recommendation is available.

Both modes use response caching with the default local tracker. It reuses a matching successful HTTP response across configurations or runs without making another provider request for that response. A cache hit adds no new search spend. It retains the original token usage and model-call latency for deployment estimates. Disable the cache when repeated calls should draw fresh responses.

Gittins can evaluate questions concurrently, with rolling slots during warm-up and concurrency within each adaptive batch. The default uses the batch size to bound concurrency. Use \verb|max_concurrent| to limit evaluations in flight or \verb|parallel=False| to run serially. Parallel execution can reduce elapsed time while each admitted evaluation retains its normal cost accounting \citep{software}.

\emph{Pause} lets scheduled work finish and holds the search until the user resumes it. \emph{Finish} ends the search after scheduled work completes. In either mode, users can resume a search from a saved checkpoint with matching settings. This reuses complete evaluations, including their scores and recorded spend. A request still in flight when a run ends unexpectedly may run again if its result was never saved. The cumulative budgets can be kept or increased when resuming \citep{software}.

\paragraph{When a search stops.} In single-objective mode, Gittins advises stopping when the best objective value from a fully evaluated assignment reaches the highest index among unfinished assignments, within numerical tolerance. In Figure~\ref{fig:single}, that first happened at 8,236 evaluations. With the default \verb|stop_on_recommendation=False|, the run continued to its 10,000-evaluation limit. Set \verb|stop_on_recommendation=True| to stop automatically on that advice \citep{software}.

In multi-objective mode, developers can use \emph{Finish} once the estimated frontier gives them enough information to choose. The selector can continue even when successive batches leave the frontier unchanged. The search otherwise continues until a budget prevents another batch, an unknown charge blocks a dollar-capped run, or all assignments have
been evaluated on every question \citep{software}.

%% file: sections/hotpotqa.tex
\section{Choosing a planner and solver on HotpotQA}
\begin{figure}[!htbp]
\centering
\includegraphics[width=\linewidth]{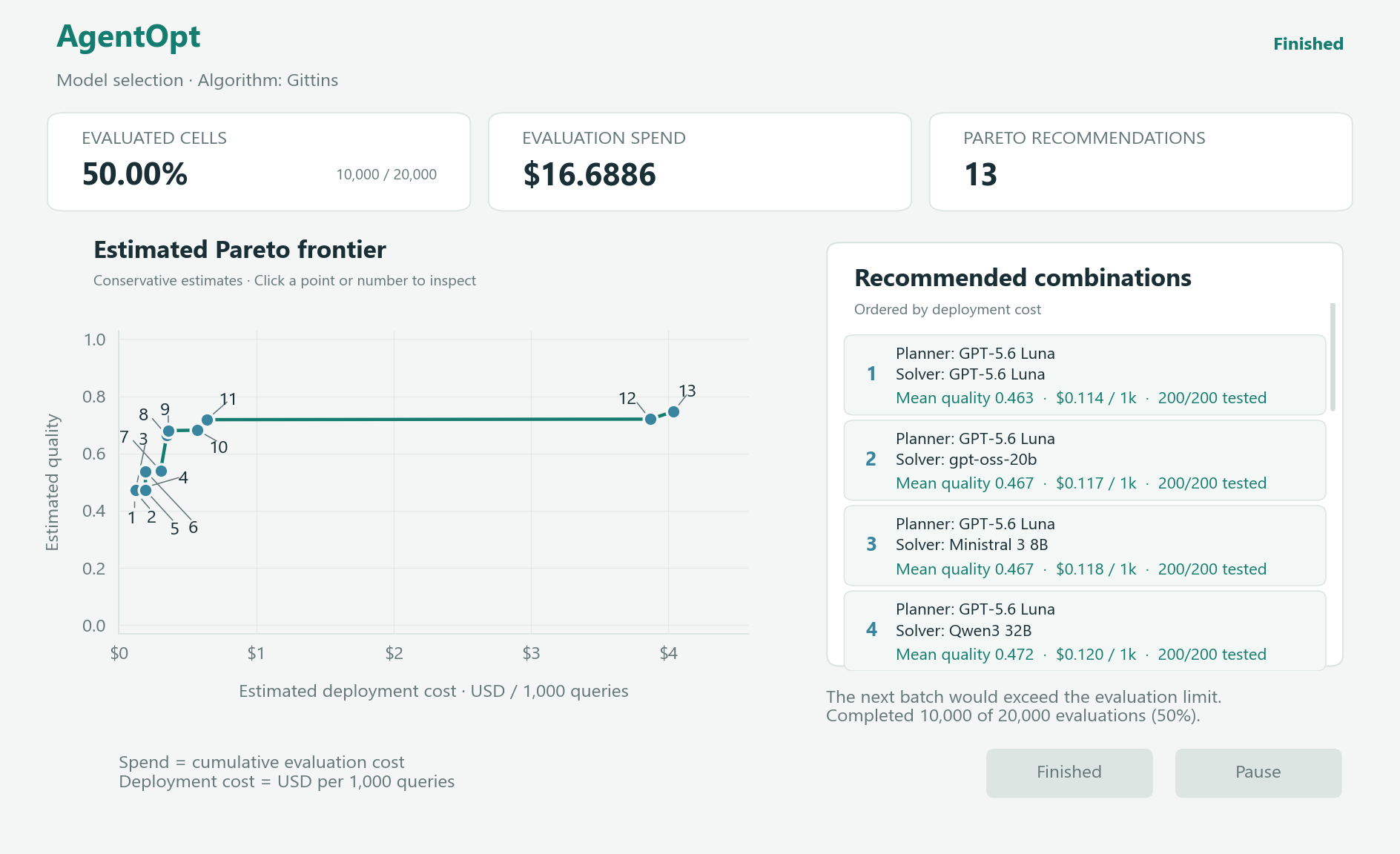}
\caption{HotpotQA replay with CC-Gittins, the multi-objective mode labeled Gittins in the interface. The 13 recommendations are numbered by increasing estimated deployment cost (USD per 1,000 queries). Both axes use the conservative estimates from Section~3. The search reached its evaluation-count limit of 10,000/20,000 cells (50\%), with \$16.6886 in recorded evaluation costs. On card~1, 200/200 means that this pair was tested on every question.}
\label{fig:local}
\end{figure}

Suppose a team has a deployment budget of \$1 per 1,000 queries. Which planner and solver should it choose? The HotpotQA benchmark lets us check a choice made under a limited search budget against complete measurements. The companion study evaluated all 100 planner--solver pairs on the same 200 questions \citep{yang2018hotpotqa,xie2026roles}. Deployment cost is estimated from token counts at the study's model prices. Fifteen pairs lie on the empirical reference frontier. Figures~\ref{fig:single} and~\ref{fig:local} each cover half the matrix. The two modes evaluated different cells, costing \$26.1341 in single-objective mode and \$16.6886 in multi-objective mode (26.7\% of exhaustive cost). Table~\ref{tab:recovery} reports exact frontier precision and recall at separate dollar-cost checkpoints.

For the team's budget, \verb|result.choose(max_cost_usd=0.001)| selected the Qwen3 Next 80B A3B planner with the gpt-oss-120b solver (recommendation~11 in Figure~\ref{fig:local}). Of the 13 recommendations, 11 met the cost limit using conservative estimates, and this pair had the highest conservative quality among them. The search had evaluated it on all 200 questions. Its mean F1 was 71.83 points at \$0.639 per 1,000 queries, with 3.1 seconds of server-side model time per query. A check against the full matrix confirmed that it also had the highest measured F1 of the 42 pairs within budget.

Two comparisons in the \href{https://agentoptimizer.github.io/agentopt/benchmark-results/frontiers/}{public Explorer} show what the extra spending buys. With gpt-oss-120b as solver, the Qwen3 32B planner scored 70.04 F1 points at \$0.630 per 1,000 queries. Switching to the selected planner raised F1 by 1.79 points for 1.4\% more cost. Keeping that planner and switching the solver to DeepSeek R1 raised F1 to 72.00 points at \$3.87 per 1,000 queries. Based on the unrounded means, this solver change raised F1 by 0.18 points at 6.05 times the cost, putting the pair above the team's limit \citep{explorer}.

A separate retrospective analysis used the full reference frontier to identify the first saved checkpoint covering both endpoints and at least 95\% of the reference curve, with at least 95\% of recommended pairs close to it \citep{projectpages}. All 20 runs met the criterion. Mean evaluation cost at these checkpoints was \$9.93, 84.1\% below the \$62.58 exhaustive cost. Mean exact precision was 97.66\% and recall was 64.33\%. Nearby pairs can trace the same trade-offs even when some reference pairs are missing. The full frontier needed for this check is unavailable during online search.

{\small\noindent\emph{Geometric coverage.} Distances use full-matrix means on log-cost and linear-F1 axes. Coverage is the fraction of 501 equally spaced positions along the reference curve's arc within reach of the recommended curve. The latter joins recommended pairs that are nondominated at their full-data means. All three tests use a distance tolerance of 3\% of the plot diagonal.\par}

\paragraph{Viewing your own run.}
Open \emph{Submitted runs} in the Pareto Explorer to inspect a shared workflow. The desktop selector uses conservative estimates of full-benchmark quality and cost, which equal the measured means once a pair has been fully evaluated. The Explorer averages only the questions tested for each pair and leaves unobserved cells empty. Compare sample counts and coverage when pairs were tested on different questions.

To share numerical results from a Python workflow like the one in Section~2, enable upload, set \texttt{benchmark\_name}, and pass \texttt{sharing=SharingOptions(numerical\_results=True)} to \texttt{ModelSelector}. For the built-in single-role \texttt{agentopt-benchmark} runner, use \verb|--confirm-sharing|, \verb|--share-numerical-results|, and \verb|--no-share-text|. Eligible submissions appear in the public Explorer. Sharing questions, responses, and traces with the receiver requires a separate choice. The SDK saves \texttt{results.json}, evaluation traces, and the final chart in the reported run folder. Use \texttt{upload=False} in Python or \verb|--no-upload| in the CLI to keep results local \citep{software,explorer}. The \href{https://github.com/AgentOptimizer/agentopt/blob/21aa12a579abfcb634df68fadf23ee431230d9f7/docs/submission-format.md\#submit-from-a-runner-or-python}{submission guide} includes a Python example.

%% file: sections/evaluation.tex
\section{How much does the model in each role matter?}
The deployment example varies one role at a time. To assess sensitivity across the full grid, we used the \href{https://github.com/AgentOptimizer/agentopt-research/tree/9be395d59558c9612e7707010b6600134ca345c4/data}{complete HotpotQA and MathQA matrices}. Within each benchmark, all 100 pairs use the same 200 questions, with ten candidate models per role. Table~\ref{tab:roles} varies one role at a time and computes quality and cost ranges separately.

\begin{table}[htbp]
\centering
\caption{Sensitivity to changing one role while holding its partner fixed. For each fixed partner, take the highest minus the lowest 200-question mean across candidates in the role being varied. Each entry reports the median of these ranges. Quality is measured in F1 points on a 0--100 scale for HotpotQA and in accuracy percentage points for MathQA. Cost is estimated USD per 1,000 queries.}
\label{tab:roles}
\begin{tabular}{llrr}
\toprule
Benchmark & Role varied & Median quality range & Median cost range (USD)\\
\midrule
HotpotQA & Planner & 37.4 & 10.00\\
         & Solver & 15.5 & 7.26\\
MathQA   & Answerer & 22.0 & 45.06\\
         & Critic & 3.0 & 9.48\\
\bottomrule
\end{tabular}
\end{table}

Planners on HotpotQA and answerers on MathQA had the larger median ranges for both quality and cost. Ministral 3 8B led with four of the ten HotpotQA solvers, and three other planners led with the remaining six. As MathQA answerer, Claude Opus 4.6 reached at least 95\% accuracy with eight of ten critics. Different pairs can set the quality and cost extremes, so compare both changes for the same model replacement.

\paragraph{Which assignments lie on the frontier?}
Appendix~\ref{app:pareto-frontiers} lists all empirical Pareto-optimal assignments for HotpotQA and MathQA. Of the 15 HotpotQA frontier pairs, the five cheapest used GPT-5.6 Luna as planner and the two highest-scoring used DeepSeek R1 as solver. The payoff from changing solvers depended on the planner. With Qwen3 32B, switching from gpt-oss-120b to DeepSeek R1 raised F1 from 70.04 to 74.66 and estimated cost from \$0.630 to \$4.038 per 1,000 queries. With Qwen3 Next 80B A3B, the same switch raised cost from \$0.639 to \$3.867 for a change from 71.83 to 72.00 F1 points. Computed from unrounded means, the two switches added similar costs (\$3.41 and \$3.23 per 1,000 queries) and yielded markedly different F1 gains (4.62 and 0.18 points).

On MathQA, gpt-oss-20b was the critic in three of six frontier pairs, including the cheapest and the most accurate. Using it in both roles gave 94\% accuracy at \$0.468 per 1,000 queries. Changing only the critic to Claude Opus 4.6 gave 95\% at \$5.698. Reversing their roles gave the highest accuracy, 97.5\%, at \$42.219. Swapping roles raised both accuracy and cost. Each is on the frontier. At its cost it achieves the best accuracy, and at its accuracy it has the lowest cost. Teams can use the cheaper pair if it meets their target and pay for the reversed pair when they need higher accuracy.

In these benchmarks, roles differed in sensitivity, and the effect of a model change depended on its partner and role. Evaluating complete assignments captures these effects. Pareto recommendations let developers compare the resulting trade-offs. From the report source bundle, run \verb|python analysis/pareto_roles.py RESEARCH_CHECKOUT| using the linked data revision.

\section{Evaluation and reproducibility}
The companion study replayed eight quality--cost benchmarks with two to five roles and up to 1,681 assignments \citep{xie2026roles}. MathQA uses the dataset of \citet{amini2019mathqa}. Six benchmarks use records from \href{https://github.com/waetr/SCOPE-LLM-optimizer}{SCOPE} \citep{huang2026scope}, retaining assignments with a score and known cost on every question. Offline replay reads the scores and recorded estimated API costs of the selected cells from the existing matrix, without making new model calls. The complete matrix defines the reference frontier and exhaustive cost.

From the 10\% to the 30\% cost checkpoint in Table~\ref{tab:recovery}, mean recall rose on seven benchmarks and held at 89\% on BIRD Dev. Precision held or improved on all eight. Restaurant Test recall rose from 38\% to 78\%. At 30\% cost, recall ranged from 65\% on MathQA and Bing Query Logs to 100\% on Stack Overflow. Restaurant Test has three reference assignments and Bing Query Logs has sixteen, so each recovered assignment contributes a different share of recall. Figures~\ref{fig:single} and~\ref{fig:local} budget 50\% of evaluation cells.

\begin{table}[H]
\centering
\caption{Exact recovery of the quality--cost frontier at 10\% and 30\% of exhaustive evaluation cost. For each seed, each checkpoint uses the last recommendation set whose recorded evaluation cost, including warm-up, is at or below the threshold. Precision is the share of recommendations on the reference frontier. Recall is the share of that frontier recovered. Parentheses give candidate counts. Values are means over 20 search seeds, rounded to whole percentages \citep[Secs.~5.1--5.2]{xie2026roles}.}
\label{tab:recovery}
\begin{tabular}{lrrrr}
\toprule
& \multicolumn{2}{c}{10\% cost checkpoint} & \multicolumn{2}{c}{30\% cost checkpoint}\\
\cmidrule(lr){2-3}\cmidrule(lr){4-5}
Benchmark & Precision (\%) & Recall (\%) & Precision (\%) & Recall (\%)\\
\midrule
HotpotQA (100) & 97 & 58 & 99 & 74\\
MathQA (100) & 94 & 51 & 96 & 65\\
Bing Query Logs (1,681) & 77 & 43 & 85 & 65\\
BIRD Dev (75) & 100 & 89 & 100 & 89\\
BIRD Mini-Dev (1,115) & 68 & 50 & 82 & 80\\
Restaurant Test (36) & 88 & 38 & 92 & 78\\
Restaurant Valid (972) & 77 & 54 & 88 & 80\\
Stack Overflow (23) & 97 & 98 & 100 & 100\\
\bottomrule
\end{tabular}
\end{table}

\paragraph{Latency.} AgentOpt records latency for individual model calls. The optional single-objective latency penalty uses workflow runtime per query, with time saved by cache hits added back and scoring time excluded. The software's Pareto selector uses quality and deployment cost. The companion study's three-objective experiments and the corresponding Explorer views use cumulative server-side model time per query, excluding tool execution \citep{xie2026roles,explorer}. Measure the complete workflow in the serving environment for end-to-end deployment latency.

\paragraph{Reproducing the reported results.} The arXiv ancillary files include a guide (\texttt{REPRODUCE.md}) with fixed software and data versions and commands to replay Figures~\ref{fig:single} and~\ref{fig:local} and reproduce the role analysis. The guide also links to the archived results for Table~\ref{tab:recovery}.

\paragraph{Held-out evaluation.} Appendix~M of the companion study evaluated frozen recommendation sets using assignments with complete records on both splits \citep[Table~4]{xie2026roles}. BIRD used 27 shared assignments from the Mini-Dev and Dev pools. Search used 500 Mini-Dev queries. Test used 1,033 Dev queries after removing the 500 overlaps and one duplicate occurrence. Table~\ref{tab:recovery} uses all 75 complete Dev assignments for its Dev-only replay. Restaurant used 36 shared assignments, 156 Valid queries for search, and 86 Test queries for scoring.

For each of 20 search seeds on the fixed splits, the study froze the latest set within 10\% and 30\% of the shared search matrix's exhaustive cost, including warm-up. It rescored the entire set on test queries and compared it with the test frontier of the same pool. Precision is the fraction of frozen recommendations on that frontier, and recall is the fraction of the frontier recovered. At both checkpoints, all BIRD seeds returned the same two of the three test-frontier assignments. On Restaurant at 30\%, mean precision was 48\% and mean recall was 67\%. Some search recommendations were dominated on test queries.

For your workflow, use the \href{https://agentoptimizer.github.io/agentopt/getting-started/your-benchmark/}{benchmark guide} to search with representative queries. Before deployment, fix the assignment selected for your budget and measure its quality and cost on held-out queries.

%% file: sections/pareto_frontiers.tex
\section{Full-data Pareto-optimal model assignments}
\label{app:pareto-frontiers}

These tables give the empirical reference frontiers from the \href{https://github.com/AgentOptimizer/agentopt-research/tree/9be395d59558c9612e7707010b6600134ca345c4/data}{complete evaluation matrices}. Figure~\ref{fig:local} shows CC-Gittins estimates from the budget-limited replay. We determine frontier membership using unrounded mean quality and deployment cost. Model time is supplemental and measures cumulative server-side model time per query.

\begin{table}[H]
\centering
\caption{Full-data quality--cost Pareto frontier on HotpotQA. This empirical reference frontier uses evaluations on all 200 questions for each configuration. F1 is on a 0--100 scale. Deployment costs use the study's recorded model prices, and rows are sorted by increasing deployment cost.}
\label{tab:hotpotqa-full-frontier}
\small
\begin{tabular*}{\linewidth}{@{\extracolsep{\fill}}llrrr@{}}
\toprule
Planner & Solver & Mean F1 & \shortstack[r]{Deployment cost\\(USD per 1,000 queries)} & \shortstack[r]{Mean model time\\(s/query)}\\
\midrule
GPT-5.6 Luna         & GPT-5.6 Luna         & 46.26 & 0.114 &  7.92\\
GPT-5.6 Luna         & gpt-oss-20b          & 46.70 & 0.117 &  7.86\\
GPT-5.6 Luna         & Ministral 3 8B       & 46.71 & 0.118 &  7.84\\
GPT-5.6 Luna         & Qwen3 32B            & 47.17 & 0.120 &  7.85\\
GPT-5.6 Luna         & DeepSeek R1          & 47.19 & 0.192 &  7.89\\
gpt-oss-20b          & GPT-5.6 Luna         & 53.81 & 0.193 &  3.92\\
gpt-oss-20b          & Ministral 3 8B       & 54.25 & 0.265 &  4.35\\
Ministral 3 8B       & GPT-5.6 Luna         & 67.48 & 0.307 & 50.17\\
Qwen3 32B            & GPT-5.6 Luna         & 68.61 & 0.311 & 27.14\\
Qwen3 Next 80B A3B   & GPT-5.6 Luna         & 68.89 & 0.330 & 13.52\\
Ministral 3 8B       & gpt-oss-20b          & 68.99 & 0.441 &  5.64\\
Qwen3 32B            & gpt-oss-120b         & 70.04 & 0.630 &  2.66\\
Qwen3 Next 80B A3B   & gpt-oss-120b         & 71.83 & 0.639 &  3.07\\
Qwen3 Next 80B A3B   & DeepSeek R1          & 72.00 & 3.867 &  3.11\\
Qwen3 32B            & DeepSeek R1          & 74.66 & 4.038 &  3.00\\
\bottomrule
\end{tabular*}
\end{table}

\begin{table}[H]
\centering
\caption{Full-data quality--cost Pareto frontier on MathQA. This empirical reference frontier uses evaluations on all 200 questions for each configuration. Deployment costs use the study's recorded model prices, and rows are sorted by increasing deployment cost.}
\label{tab:mathqa-full-frontier}
\small
\begin{tabular*}{\linewidth}{@{\extracolsep{\fill}}llrrr@{}}
\toprule
Answerer & Critic & Accuracy (\%) & \shortstack[r]{Deployment cost\\(USD per 1,000 queries)} & \shortstack[r]{Mean model time\\(s/query)}\\
\midrule
Ministral 3 8B  & gpt-oss-20b        & 85.00 &  0.387 & 13.30\\
Ministral 3 8B  & Qwen3 Next 80B A3B & 87.00 &  0.441 & 10.09\\
gpt-oss-20b     & gpt-oss-20b        & 94.00 &  0.468 &  4.23\\
gpt-oss-20b     & Claude Opus 4.6    & 95.00 &  5.698 &  7.20\\
Claude Opus 4.6 & Kimi K2.5          & 97.00 & 40.009 & 18.39\\
Claude Opus 4.6 & gpt-oss-20b        & 97.50 & 42.219 & 17.09\\
\bottomrule
\end{tabular*}
\end{table}

%% file: release-sources.bib
@misc{hua2026agentopt,
 author={Wenyue Hua and Sripad Karne and Qian Xie and Armaan Agrawal and Nikos Pagonas and Kostis Kaffes and Tianyi Peng},
 title={{AgentOpt} v0.1 Technical Report: Client-Side Optimization for {LLM}-Based Agent},
 year={2026}, howpublished={arXiv:2604.06296v2}, url={https://arxiv.org/abs/2604.06296v2}}

@misc{xie2026roles,
 author={Qian Xie and Yueli He and Wenyue Hua and Sripad Karne and Armaan Agrawal and Nikos Pagonas and Eugene Wu and Kostis Kaffes and Tianyi Peng and Nairen Cao},
 title={Which Model for Which Role? {Cost}-Efficient {Pareto} Recommendation for {LLM} Agentic Workflows},
 year={2026}, howpublished={arXiv:2610.26676v3}, url={https://arxiv.org/abs/2610.26676v3}}

@misc{software,author={{AgentOpt contributors}},title={{AgentOpt} software},year={2026},url={https://github.com/AgentOptimizer/agentopt}}

@misc{explorer,author={{AgentOpt contributors}},title={{Pareto Explorer} and benchmark data},year={2026},url={https://agentoptimizer.github.io/agentopt/benchmark-results/frontiers/}}

@misc{projectpages,author={{AgentOpt contributors}},title={{AgentOpt} in action: {HotpotQA} search cost and recommended configurations},year={2026},url={https://agentoptimizer.github.io/agentopt/}}

@inproceedings{yang2018hotpotqa,
 author={Zhilin Yang and Peng Qi and Saizheng Zhang and Yoshua Bengio and William Cohen and Ruslan Salakhutdinov and Christopher D. Manning},
 title={{HotpotQA}: A Dataset for Diverse, Explainable Multi-hop Question Answering},
 booktitle={Proceedings of EMNLP}, year={2018}, pages={2369--2380}, doi={10.18653/v1/D18-1259}, url={https://aclanthology.org/D18-1259/}}

@inproceedings{amini2019mathqa,
 author={Aida Amini and Saadia Gabriel and Shanchuan Lin and Rik Koncel-Kedziorski and Yejin Choi and Hannaneh Hajishirzi},
 title={{MathQA}: Towards Interpretable Math Word Problem Solving with Operation-Based Formalisms},
 booktitle={Proceedings of NAACL-HLT}, year={2019}, pages={2357--2367},
 doi={10.18653/v1/N19-1245}, url={https://aclanthology.org/N19-1245/}}

@inproceedings{huang2026scope,
 author={Yiqian Huang and Shiqi Zhang and Tianyuan Jin and Xiaokui Xiao},
 title={{SCOPE}: Cost-Efficient Model Selection for Compound {AI} Systems under Quality Constraints},
 booktitle={Proceedings of the 32nd ACM SIGKDD Conference on Knowledge Discovery and Data Mining V.2},
 year={2026}, pages={1922--1931}, doi={10.1145/3770855.3818067}}
